\pdfoutput=1
\documentclass[11pt]{article}
\usepackage[preprint]{acl}
\usepackage{times}
\usepackage{latexsym}
\usepackage[T1]{fontenc}
\usepackage[utf8]{inputenc}
\usepackage{microtype}
\usepackage{inconsolata}
\usepackage{graphicx}
\usepackage{booktabs}
\usepackage{multirow}
\usepackage{amsmath}
\usepackage{tikz}
\usetikzlibrary{positioning,arrows.meta,shapes.geometric,fit}
\usepackage{hyperref}

\author{Zhai Wenjia \\
  Unaffiliated \\
  \texttt{zhaiwenjia0311@163.com}}

\title{Less Is More: Modern General Agent Paradigm}

\begin{document}

\maketitle

\begin{abstract}
Less is more. A modern general agent, we argue, owes its reliability not
to a stronger model but to \emph{stronger constraint mechanisms and more
restrained design}: one model loop, one tool-dispatch path, default-deny
permissions, explicit budgets, durable state, and the discipline to
defer---or delete---everything that cannot yet be kept correct. We ground
that thesis in a retrospective over the full development history of two
real repositories: a multi-user agent runtime (3{,}242 commits, 386 pull
requests, $\approx$174k lines of Python) and a model gateway it depends
on (187 commits, 45 pull requests, $\approx$48k lines of Go), with
pull-request activity from 2026-10-15 to 2026-12-15.
Mining commits, pull-request motivations, specification documents, and an
engineering-requirements ledger, we (i)~define the \emph{minimal agent} as an agent
loop plus tool-calling capability, layering the rest of the runtime by
when it must arrive (before the first real user vs.\ deferrable) with the
cost of each deferral; (ii)~extract an ordering methodology grounded in
\emph{irreversibility~$\times$~recovery cost~$\times$~dependency} and validate
it phase-by-phase against the actual timeline; (iii)~recast two dozen
documented defects as twelve \emph{invariants} with symptoms, fixes, and
transferable prevention mechanisms; and (iv)~publish the final capability set with an
honest implemented/planned/not-built partition. We further distill the
project's quality process---numbered requirement ledger, contract-guard
tests, mutation-based self-verification, and multi-round independent review
---into a replicable methodology with its measured cost. Throughout the record,
model-facing work is a thin minority: the changes that mattered were
constraints added and surface removed. All claims are traced to commits,
PRs, or file:line evidence.
\end{abstract}

\section{Introduction}
\label{sec:intro}

A modern general agent is usually presented as a model story: a bigger
context window, a stronger planner, a better tool-calling benchmark. This
paper argues the opposite thesis, drawn from a complete engineering
record: \emph{an agent is only as good as its constraints}. The model
facing layer is thin and replaceable; what makes a runtime trustworthy is
a small set of mechanisms that make wrong states hard to reach---one
model loop, one tool-dispatch path, default-deny permissions, explicit
budgets, durable state---together with the restraint to defer, and
sometimes delete, everything else until those mechanisms can carry it.
Practitioners rebuilding an agent runtime also face a sequencing problem
that no API reference answers: which semantics must be correct before
anything else is layered on top, and which capabilities can wait. This
paper reports a retrospective over the complete, auditable development
history of two production repositories---a multi-user agent runtime and
the model gateway it depends on---and extracts from that history a
transferable engineering methodology.

Our evidence base is unusually concrete: 386 runtime pull requests and 45
gateway pull requests with recorded motivations, 3{,}242 commits on the
current branch, 429 dated development batches containing specifications
and machine-checked evidence, 106 design/research documents, and a test
suite of 8{,}780 cases. Every claim below is traceable to a pull
request, commit, or file location.

We advance five transferable claims, each grounded in this case:

\begin{enumerate}
\item \textbf{Order work by irreversibility, not by feature value.}
  Ownership, permission direction, money precision and failure
  classification must be pegged before features depend on them; the
  project's very first pull request of the resumed line is a
  default-deny permission change justified by the irreversibility of
  blacklist failures (PR \#1), and every later retrofit of these
  semantics cost a migration or a guard that refuses to start.
\item \textbf{A minimal agent is just a loop and a tool path; most of
  what is showcased can wait.} The kernel is two capabilities---an agent
  loop and tool dispatch (\S\ref{sec:minimal}); five layers (context
  budget, durable state, sandboxing, streaming, auth/observability) make
  it usable before the first real user; sub-agents, memory, web front
  ends, queues and knowledge retrieval are all deferrable---but their
  \emph{semantics} (precision, ownership, completion criteria) must be
  frozen early even when the features are late.
\item \textbf{Caveats are invariants.} Twenty-five documented defects
  collapse into twelve invariants (\S\ref{sec:caveats}) whose violations
  are category or wiring errors rather than logic errors; each is
  cheaply prevented by contract tests, AST assertions, or mutation
  proofs, and each had violated a green test suite at least once before
  it was caught.
\item \textbf{Process is an architectural component.} A numbered
  requirement ledger, a single gate shared by laptops and CI, the
  two-sample rule for assertions, and multi-round independent review
  survived 386 pull requests with measurable cost (at least 270
  documented corrections across 20 audit PRs) and are what kept
  "green" honest (\S\ref{sec:process}).
\item \textbf{Separate the model plane from the agent plane.} Moving
  vendor credentials, protocol adaptation and cost accounting into a
  separate gateway process concentrates variability where it changes
  fastest, and lets both sides keep a single source of truth (model
  list, charge source) that the other side cannot silently override.
\end{enumerate}

The paper proceeds as follows: \S\ref{sec:related} positions these
claims against the agent and software-engineering literature;
\S\ref{sec:setup} describes the case study; \S\ref{sec:minimal} defines
the minimal viable agent; \S\ref{sec:ordering} presents and validates the
ordering rubric; \S\ref{sec:caveats} converts defects into invariants;
\S\ref{sec:capabilities} inventories the final capability set;
\S\ref{sec:process} distills the quality process; \S\ref{sec:limits}
states honestly what depends on this project's peculiarities; and
\S\ref{sec:conclusion} ends with a migration checklist.

\section{Related Work}
\label{sec:related}

\paragraph{Tool-use agents.}
Interleaving reasoning with external actions is the canonical agent loop
\citep{yao2022react}; tool use is well studied \citep{schick2023toolformer},
and practitioner guidance favors simple, composable patterns
\citep{anthropic2024building}. Our contribution is not a new loop but the
\emph{engineering ordering} and \emph{failure semantics} around it.

\paragraph{Agent evaluation.}
GAIA measures real-world assistants \citep{mialon2023gaia}; $\tau$-bench and
$\tau^2$-bench evaluate tool--agent--user interaction
\citep{yao2024tbench,barres2025tau2}; evaluation discipline itself
determines research quality \citep{kapoor2024agentsmatter}. We treat these
workloads as downstream checks and focus on the runtime engineering that
makes them reproducible.

\paragraph{Contracts, invariants, defense in depth.}
Design by contract \citep{meyer1992applying}, contract tests
\citep{fowler2018contract}, and layered defenses
\citep{owasp2026principles} supply our organizing principles: every caveat
in \S\ref{sec:caveats} is restated as an invariant with a guard test.

\paragraph{Observability of LLM systems.}
GenAI telemetry conventions are maturing \citep{otel2026genai}; for us
observability is a product principle---a fault that reaches the user as a
business error is a defect (\S\ref{sec:caveats}).

\section{Case Study: Two Repositories, One Loop}
\label{sec:setup}

\subsection{Subject systems}

Our evidence base is the full development history of two production
repositories built by a single team between March and December 2026.

\begin{description}
\item[Agent runtime (\texttt{FlyingAgent}).]
  FlyingAgent is a multi-user, multi-tenant agent system with three front
  ends (TUI, Web UI, REST) sharing a single model loop and a single
  tool-dispatch path. Accounts, balances, model permissions, run/turn
  ledgers, queue leases, and file records live in PostgreSQL; sessions
  and memory live on the filesystem; every run executes inside a
  dedicated container. The development history reported here lives in
  the repository \texttt{next\_gen\_agent\_system}; the project is at
  \url{https://github.com/zhaiwenjia/FlyingAgent} (not yet open-sourced
  at the time of writing).
\item[Model gateway (\texttt{FlyingGateway}).]
  A separate Go repository (branch \texttt{main}) and process that owns vendor credentials, the model
  registry and rate table, protocol adaptation, caller authentication,
  upstream concurrency control, and cost reporting back to the runtime.
  The runtime holds no vendor API keys; \texttt{GET /v1/models} on the
  gateway is the single source of truth for the model list
  \citep{fg-repo}.
\end{description}

\begin{table*}[t]
\centering
\small
\begin{tabular}{lrr}
\toprule
Metric (measured 2026-12-15) & Runtime & Gateway \\
\midrule
Commits (mainline) & 3{,}242 & 187 \\
Pull requests (all time)     & 386      & 45  \\
Production code files        & 583      & 208 \\
Production code lines        & 174{,}269 & 48{,}229 \\
Test files / lines           & 764 / 215{,}277 & 98 / --- \\
Design documents (\texttt{docs/*.md}) & 106 & --- \\
Development batches (\texttt{progress/*/SDD.md}) & 429 & --- \\
Verification scripts (\texttt{verify/}) & 140 & --- \\
Full-gate test cases (last green run) & 8{,}780 & --- \\
\bottomrule
\end{tabular}
\caption{Scale of the two subject repositories, recounted 2026-12-15
from the working tree (the repositories carry uncommitted development
changes, so line counts drift). Runtime lines count \texttt{src/**/*.py};
gateway lines count \texttt{*.go} excluding \texttt{.git}. The 8{,}780 figure is the case count of the last recorded
\texttt{gate all} run with 0 failures and 0 skips (commit
\texttt{ebf7a41d2}).}
\label{tab:scale}
\end{table*}

Table~\ref{tab:scale} summarizes the scale. The test suite is larger than
the production code base---an outcome of the project's process
(\S\ref{sec:process}) rather than a starting assumption.

\subsection{Architecture and responsibility split}

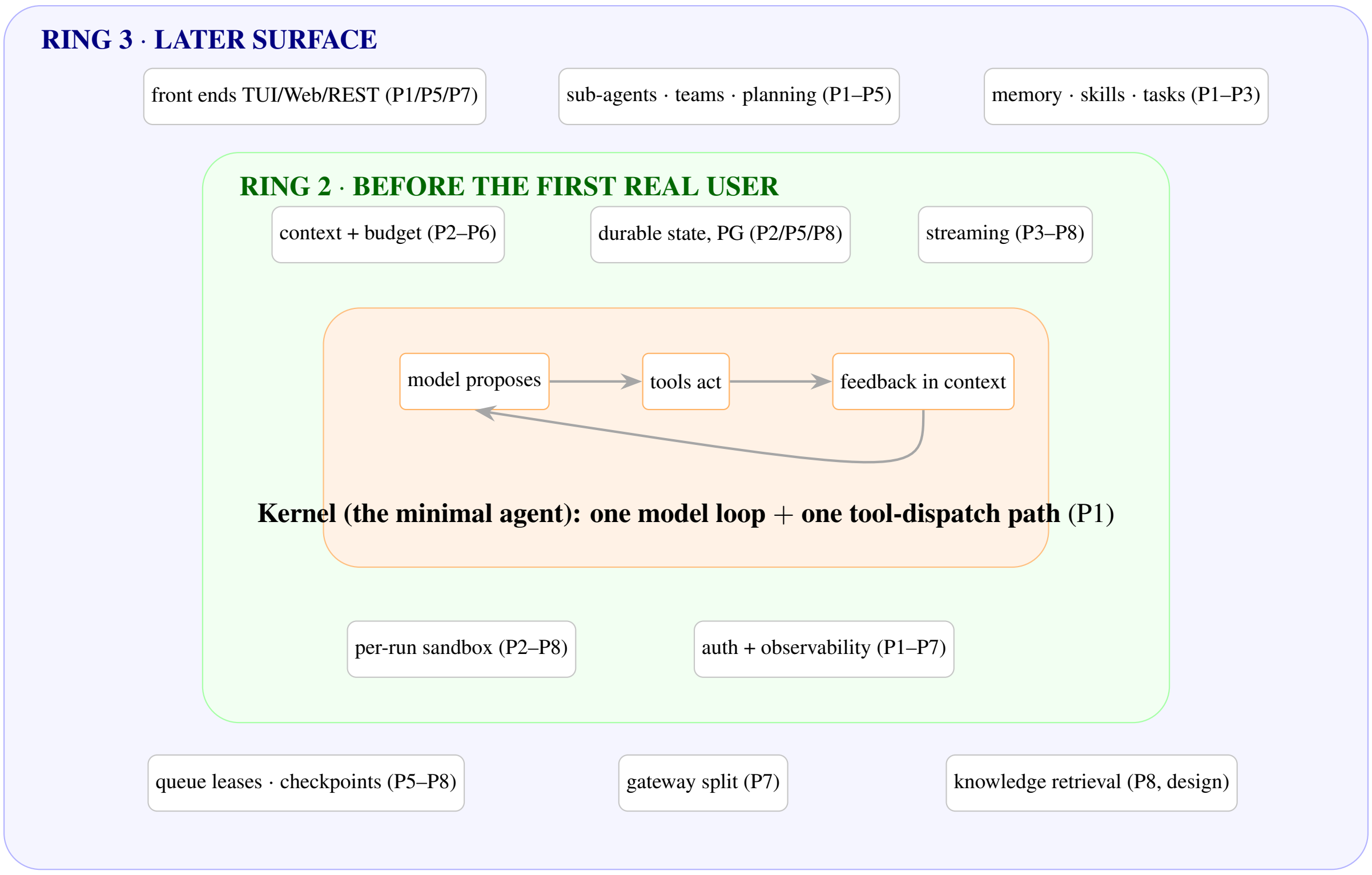
\begin{figure*}[t]
\centering
\begin{tikzpicture}[
  font=\footnotesize,
  ring/.style={draw, rounded corners=12pt},
  chip/.style={draw=gray!45, rounded corners=3pt, fill=white, align=center, inner sep=2.5pt, minimum height=6.5mm, font=\scriptsize},
  loopstep/.style={draw=orange!60, rounded corners=2pt, fill=white, align=center, inner sep=2.5pt, minimum height=6.5mm, font=\scriptsize},
  arrow/.style={-{Stealth[length=2.5mm]}, thick, gray!70}
]
\node[ring, fill=blue!4, draw=blue!30] (outer) at (8.0,-5.0) [minimum width=158mm, minimum height=100mm] {};
\node[ring, fill=green!5, draw=green!35] (mid) at (8.0,-5.0) [minimum width=112mm, minimum height=66mm] {};
\node[ring, fill=orange!10, draw=orange!50] (kframe) at (8.0,-5.0) [minimum width=84mm, minimum height=30mm] {};
\node[anchor=north west, text=blue!50!black, font=\footnotesize\bfseries] at ([xshift=3mm,yshift=-1.5mm]outer.north west) {RING 3 $\cdot$ LATER SURFACE};
\node[anchor=north west, text=green!40!black, font=\footnotesize\bfseries] at ([xshift=3mm,yshift=-1.5mm]mid.north west) {RING 2 $\cdot$ BEFORE THE FIRST REAL USER};
\node[chip] at (3.7,-1.05) {front ends TUI/Web/REST (P1/P5/P7)};
\node[chip] at (8.5,-1.05) {sub-agents $\cdot$ teams $\cdot$ planning (P1--P5)};
\node[chip] at (13.1,-1.05) {memory $\cdot$ skills $\cdot$ tasks (P1--P3)};
\node[chip] at (3.6,-9.0) {queue leases $\cdot$ checkpoints (P5--P8)};
\node[chip] at (8.2,-9.0) {gateway split (P7)};
\node[chip] at (12.7,-9.0) {knowledge retrieval (P8, design)};
\node[chip] at (4.55,-2.65) {context + budget (P2--P6)};
\node[chip] at (8.4,-2.65) {durable state, PG (P2/P5/P8)};
\node[chip] at (11.7,-2.65) {streaming (P3--P8)};
\node[chip] at (5.4,-7.45) {per-run sandbox (P2--P8)};
\node[chip] at (9.6,-7.45) {auth + observability (P1--P7)};
\node[loopstep] (prop) at (5.55,-4.35) {model proposes};
\node[loopstep] (act) at (8.0,-4.35) {tools act};
\node[loopstep] (fb) at (10.75,-4.35) {feedback in context};
\draw[arrow] (prop.east) -- (act.west);
\draw[arrow] (act.east) -- (fb.west);
\draw[arrow] (fb.south) .. controls +(0,-8mm) .. (prop.south);
\node[align=center, font=\footnotesize] at (8.0,-5.9) {\textbf{Kernel (the minimal agent): one model loop $+$ one tool-dispatch path} (P1)};
\end{tikzpicture}
\caption{The runtime grew out of one loop. \emph{Kernel:} the model-call
cycle with a single tool-dispatch path---all the definition of a minimal
agent requires (\S\ref{sec:minimal}). \emph{Ring 2:} the layers that
should exist before the first real user. \emph{Ring 3:} the surface
accrued afterwards. Every chip carries the phase(s) in
which it arrived (P1--P8, defined in \S\ref{sec:ordering}).}
\label{fig:arch}
\end{figure*}

Figure~\ref{fig:arch} shows how the system grew out of a single loop:
the kernel (one model loop plus one tool-dispatch path) came first, the
layers needed before the first real user accreted around it, and the
wider surface---including the gateway split---arrived afterwards. Three
design axioms from the project's architecture record constrain
everything that follows: (i)~the model only proposes candidate actions;
(ii)~process state lives in the database, not in a connection's lifetime;
(iii)~modules are cut along dependency direction, so the runtime depends
on the gateway and never the reverse.

\subsection{Development window and history structure}

The runtime's current branch carries 3{,}242 commits; its GitHub pull
requests run from \#1 (merged 2026-10-15, a permission-gate change from
blacklist to whitelist) to \#386 (merged 2026-12-15). The gateway was
created on 2026-11-11 (PR \#1) and reached PR \#45 on 2026-12-15. The
timeline in \S\ref{sec:ordering} partitions this
window into phases. Every phase claim is anchored to specific
PR numbers.

\section{What Is the Minimal Agent?}
\label{sec:minimal}

\subsection{A judgement-based definition}

The minimal agent is two capabilities: an \emph{agent loop}---a
model-call loop that interleaves the model's proposals with environment
feedback and steers toward a goal---and \emph{tool calling}---one
dispatch path through which the model's proposed actions are executed.
Nothing else is part of the definition. The remaining runtime arrives in
layers: context assembly, durable session state, sandboxing, streaming,
and authentication with minimal observability are what turn the kernel
into something a real user can rely on, and they should exist before
that first real user---but they are layers on the kernel, not pieces of
it. In checklist form: the kernel is \emph{agent loop} and \emph{tool
dispatch}; the pre-user layers are context assembly with a token budget,
durable session and run state, per-run sandboxing, streaming with a
defined terminal frame, and authentication with minimal observability;
deferrable later still are accounts and billing, queue leases and
checkpoints, web front ends, sub-agents and teams, memory and skills, and
knowledge retrieval. The definition is deliberately behavioural and
decidable by checklist.

\subsection{The deferral rule}

Two patterns emerge from the deferral record.
First, \emph{deferrable features are cheap, deferrable semantics are
not}: adding sub-agents later was additive, while re-pegging money
precision, ownership rules, and failure classification required migrations
and guards that refuse to run until humans intervene. Second, every
kernel and pre-user item is a place where two interpretations of the
same event could coexist---retry vs.\ no-retry, allowed vs.\ denied, owned vs.\
unowned, failed vs.\ done---and the runtime had to pick one and make it
unrepresentable to violate.

\section{Ordering the Build: An Irreversibility Rubric}
\label{sec:ordering}

\subsection{The criterion, abstracted from the record}

The project never wrote a single sentence saying \emph{peg irreversible
semantics first}. Searching all charters, specs and progress records for
such a sentence returns nothing; what exists are fifteen statements of the
same family, quoted verbatim with their sources in
the project record. Synthesising them, we propose a three-part
rubric that other projects can apply directly:

\begin{enumerate}
\item \textbf{Irreversibility.} Fix semantics whose violation cannot be
  undone---ownership, permission direction, money precision, failure
  classification, on-disk formats---before building features on top of
  them. The very first pull request of the resumed project made
  permission default-deny because a blacklist, in its words,
  \emph{fails toward allow, and the failure is irreversible} (PR \#1
  body); the design axioms then froze record-before-execute and
  unknown-is-not-zero as principles P2 and P6.
\item \textbf{Recovery cost.} Pull forward work whose defects are cheap
  to detect and reverse: contract guards, documentation verification, and
  the test gate cost little and make every later unit of work safer.
\item \textbf{Dependency.} Follow the module DAG: gateway and protocol
  before their consumers, persistence before concurrency features,
  specification before implementation---the charter rule 6 freezes the
  spec before implementation work begins.
\end{enumerate}

The rubric explains an otherwise puzzling fact about the timeline:
several of the earliest commits add no user-visible capability at all---they
lock semantics or turn the gate green.

\subsection{Eight phases, validated against the timeline}

The two-month window (2026-10-15 to 2026-12-15; 386 merged pull
requests) falls into eight phases, which the chips of
Figure~\ref{fig:arch} cite as P1--P8: P1 (10-15 to 10-18) permission
semantics first (\#1, \#11, \#21); P2 (10-19 to 10-24) structure, then
document verification (\#31, \#41, \#47, \#89); P3 (10-25 to 10-31)
deep refactor and external evals (\#160--\#173); P4 (11-02 to 11-16)
contracts, then benchmark closeout (\#227, \#234--\#247); P5 (11-22 to
11-27) nine designs, SDD, then code (\#253--\#267); P6 (11-29 to 12-01)
requirement ledger, then capability waves (\#274--\#301); P7 (12-02 to
12-09) exit, protocol, then precision (\#303--\#347); P8 (12-10 to
12-15) defect closeout and control plane (\#353--\#386).

\subsection{What was pulled forward because it was cheap and safe}

Three categories repeatedly appear early. \emph{Contract guards}:
Pydantic constraints on every data-flow point (PR \#227) and paired
reject/allow tests turned wire-format drift into immediate red.
\emph{Documentation verification}: the burst of audit PRs (\#49--\#131)
corrected at least 270 documented errors across archived specifications
before they could mislead later work. \emph{Observability}: a trace event
vocabulary with eight families was laid into seven modules early (PR
\#28), which is why later incident forensics (the 15-millisecond
connection refusal that killed a 3-hour run, PR \#234) were possible at
all.

\subsection{What looked tempting but was correctly deferred --- or removed}

\emph{A web front end} would have multiplied concurrency bugs before the
single-user loop was sound; it arrived in phase 5 and immediately
surfaced cross-session routing defects (PR \#354)---on top of an already
tested core. \emph{The knowledge base} was specified in a 1{,}459-line
design (PR \#360) but never built, because retrieval quality does not
gate runtime correctness (\S\ref{sec:limits}). \emph{A resident session
container} was designed, then replaced by per-run containers plus a
read-only tool container after the trade-off study in
\texttt{docs/20261205-*}. And the project periodically \emph{deleted}
surface rather than adding it: the chat-completions translation layer was
removed on both sides of the gateway (runtime PR \#346; gateway PR \#34,
a $-1{,}920$-line simplification), because one protocol path is cheaper
to keep correct than two.

\section{Caveats as Invariants}
\label{sec:caveats}

The most transferable output of this retrospective is to restate each
pitfall as an \emph{invariant}: a statement that must hold at all times,
together with the symptom when it breaks, the concrete fix in this case,
and a prevention mechanism that other projects can install. Twenty-five documented defects distil into twelve invariants---each
stated as \emph{violation symptom} (fix PR) plus the guard that now
prevents it: I1~ownership from creation---zero-turn sessions could be
hijacked and tabs routed messages into the wrong session (\#354,
\#358); guard: ownership checks at every entry point. I2~identity is
content---same-named uploads overwrote bytes (\#361); guard: content
addressing plus idempotent association keys. I3~visibility equals
permission at the lowest layer---a mounted \texttt{docs} tree leaked one
session's files to another (\#361); guard: tool-level scope filter,
fail-closed. I4~dependency faults are not business errors---a database
blip became 500/401 with raw \texttt{psycopg} text (\#355, \#359);
guard: SQLSTATE classifier, 503 with fixed copy, incident ledger outside
the DB. I5~unknown is not zero---missing prices settled as zero and
refunded reserves (\#365, \#368); guard: a six-row charge decision
table. I6~precision has one home per layer---store 6 decimals, display 2
(\#362); guard: a single formatter. I7~retries must be proven on the
real exception path---wrapped SDK errors meant disconnect-retry never
fired, and a 15\,ms refusal killed a 3-hour run (\#234, \#346); guard:
carrier-type checks tested against a real server. I8~denials are
enforced at dispatch---denied tools still executed and hooks swallowed
denials (\#21, \#22, \#222); guard: paired allow/deny contract tests.
I9~a test must be able to fail and must run---shadowed definitions,
unwired components, an unanchored \texttt{.gitignore} (\#62, \#29,
\#163); guard: AST assertions and the two-sample rule. I10~one
session-id source per action family---fixing chat routing left uploads
on the shared cursor (\#358); guard: a single resolver. I11~state never
lives in process memory---restarts crashed re-queued jobs and leases
were written but unread (\#260, \#262, \#288); guard: the DB as the
fact layer. I12~completion requires positive evidence---driver errors
were recorded as done, misjudging 78 of 104 tasks (\#353); guard:
completion reason plus elapsed time.

Three cross-cutting lessons deserve prose. First, \emph{most of these
defects were not logic errors}: they were wiring errors, oracle errors,
or category errors (unknown vs.\ zero; dependency fault vs.\ business
error)---which is why prevention is mechanical (contract tests, AST
assertions, mutation proofs) rather than a matter of care. Second, every
serious invariant was violated at least once \emph{after} a green test
existed, which is why the project's process (\S\ref{sec:process})
insists that assertions demonstrate they can fail. Third, invariants
cluster at seams---between gateway and runtime, between UI and session,
between container and host---so seam ownership must be assigned before
features are built on top of it.

\section{The Final Capability Set}
\label{sec:capabilities}

The measured inventory holds 122 capability entries across 14 domains,
each verified in code rather than taken from documentation, and
partitioned into three honest tiers: 113 implemented, 5 design-only,
4 explicitly not built.

\subsection{Hard numbers behind the inventory}

The runtime exposes 52 built-in tools in 14 tool sets (measured by
loading the registry at runtime), 33 slash commands, three front ends
sharing one loop, a six-state run machine with 12 whitelisted
transitions, 37--38 PostgreSQL tables, an append-only event ledger with
monthly partitions, and a full-gate suite of 8{,}780 test cases (last
recorded green run: 0 failures, 0 skips). The gateway registers 17
endpoints, 32 rate rows, 20 routes, and one caller with hashed key and
expiry.

\subsection{What any agent needs versus what this project chose}

The transferable core is small: one model loop with streaming, retry and
truncation handling; one tool-dispatch path with dispatch-time deny; a
context budget; durable state; a per-run sandbox that fails closed;
ownership checks and minimal observability; billing semantics wherever
money moves; and a single gate with evidence-bearing changes. This
project's particular choices---Responses-first protocol, 52 tools in 14
sets, four-layer compaction, a two-ledger PG design, trust-domain
containers, yuan at 6 decimals, a 32-rule charter---may legitimately
differ elsewhere.

Two honest gaps belong in this inventory. The \emph{user knowledge base
(two-tier retrieval)} exists only as a 1{,}459-line design: the
same-day direct search tier, the nightly 01:00 ingestion process, and the
\texttt{kb\_} ledger all return zero code hits, while the older corpus
RAG (\texttt{rag\_query}, hybrid vector+BM25+RRF, index CLI, evaluation
metrics) is fully implemented. And \emph{batch evaluation is paused}: the
GAIA two-hour subset has 96 real pending tasks (52 + 44), with the
corrected driver merged in PR \#353 but no runs executed at the time of
writing.

\section{Process as Method: Making Discipline Survive Scale}
\label{sec:process}

The ordering in \S\ref{sec:ordering} only held because the project
mechanized its own process.

\paragraph{A numbered requirement ledger with machine-checked evidence.}
From PR \#274 (2026-11-29) every requirement was a file
\texttt{REQ-YYYYMMDD-NNN.md} with a status machine, decidable acceptance
criteria in \texttt{| AC | criterion | test | evidence |} columns, and
tool-written evidence that went stale when code or tests changed. On
2026-12-11 the ledger was destructively consolidated into dated batch
archives \texttt{progress/YYYYMMDD/} (commit \texttt{8c9a6990c}: 326
batches rebuilt, 786 AC evidence items migrated, 837 snapshots folded),
validated by \texttt{progressctl check} before every commit---429 batches
at measurement time.

\paragraph{One gate, shared by laptops and CI.}
\texttt{.agents/scripts/gate} is the single command source
(\texttt{lint}, \texttt{test} sharded by measured module cost,
\texttt{semver}, \texttt{quick}, \texttt{all}); CI invokes the same
script (\texttt{ci.yml}:89,104,287). Two failures are documented in the
script itself: a \texttt{PATH} prefix that displaced a test stub
(gate:18--36), and a SemVer diff that must union two change sets or local
green implies CI red (gate:114--124).

\paragraph{Assertions must prove they can fail.}
Charter rule 10 requires two samples per assertion---one always-true,
one always-false---demonstrated red against a broken implementation
before counting. Contract gates ship paired
reject/allow tests with mutation self-verification
(\texttt{test\_contracts\_gating.py}:6--17); the line-budget gate pins
its own judging expression (\texttt{test\_verify\_script\_line\_budget.py}:16--30);
a standing guard keeps every mutation anchor in \texttt{verify/} live
(\texttt{test\_verify\_mutation\_anchors.py}:22--30; 11 mutation
scripts). Evidence lands in \texttt{evidence.json}
(\texttt{ngas-evidence/v1}) with structured \texttt{red}/\texttt{green}
fields.

\paragraph{Independent multi-round review.}
Independent, read-only verification appears in 40 batch files---a
convention, not a written rule. One audit ran three rounds: \emph{FAIL}
(17 issues: 6 high, 6 medium, 5 low), \emph{FAIL} (15 of 17 closed, 1 new
regression), \emph{PASS} (zero blockers;
\texttt{docs/audits/20261129-C5-*}:7--13); a companion audit re-verified
all 768 \texttt{file:line} citations.

\paragraph{Cost, honestly counted.}
Across 386 PRs, 20 titles quantify corrections summing to 270---a
floor (PR \#122 alone reports 52 errors in archived documents). The
ledger itself collided: parallel lines double-issued requirement numbers
five times, batch numbers three times, snapshot numbers three rounds.
The gate was never uniformly green---a line-budget gate was red on
\texttt{main} before the work began (1{,}166 $>$ 1{,}000), and one
migration run went \texttt{EXIT=1} to \texttt{EXIT=0} over 8{,}285
assertions. The honest summary: \emph{green is a point in time}, and the
process exists to make each point expensive to fake.

\section{Generalization and Limits}
\label{sec:limits}

\subsection{What depends on this project's specific conditions}

\begin{itemize}
\item \textbf{Single-machine, single-team topology.} Queue, leases and
  advisory locks assume one PostgreSQL instance; the PgBouncer and
  multi-replica notes are untested in production, so distributed failure
  modes (split brain, cross-replica lease fights) are \emph{not} covered.
\item \textbf{Python + PostgreSQL as the only state source.} The
  two-ledger design and SQLSTATE classification transfer to other SQL
  databases, but the concrete error taxonomies (I4) are psycopg-specific.
\item \textbf{One gateway at the boundary.} Concentrating vendor
  variability in a separate process was deliberate; teams embedding SDKs
  in-process must enforce the same invariants (I5--I7) locally.
\item \textbf{Human-in-the-loop governance.} Multi-round review assumes a
  small, disciplined team; its cost (\S\ref{sec:process}) may not
  amortise for one developer, and benefits were not measured against a
  control group.
\end{itemize}

\subsection{Known gaps and unimplemented promises (as of 2026-12-15)}

\begin{itemize}
\item The user knowledge base is design-only; RAG citations are not
  rendered in the web front end; cancellation on user interrupt is
  explicitly not implemented.
\item Tool-level document scope (I3) does not cover \texttt{shell}
  commands; the mount-level fix awaits a decision. When session metadata
  is unavailable, filtering falls back to none, and a DB outage degrades
  visibility rather than failing the turn.
\item CI runs only for PRs targeting \texttt{main}; the \texttt{v2}
  line's green evidence is primarily the local gate, and the 8{,}780
  figure comes from local logs, not CI artifacts.
\item GAIA batch evaluation is paused with 96 tasks pending; benchmark
  claims (e.g., 78.0\% on $\tau^3$-bench, PR \#247) are single-run
  results, not controlled comparisons.
\item A 3.5-month history gap (2026-06-25 to 10-14) is inexplicable from
  the repository alone; we certify topology continuity only.
\item Three-round review is a practice, not a rule; global rejection
  counts were never aggregated (per-object numbers only,
  \S\ref{sec:process}).
\end{itemize}

\section{Conclusion: A Migration Checklist}
\label{sec:conclusion}

The hard part of building an agent runtime is not the model loop; it is
knowing which decisions must be right the first time. For a team
rebuilding such a system elsewhere, we condense this paper into fifteen
actions, in the order this case study suggests:

\begin{enumerate}
\item Make permission default-deny in the first change, and record why
  (blacklist failures fail open and are irreversible; PR \#1).
\item Commit to one model loop, one tool-dispatch path, and one state
  ledger before adding features; guard the count with architecture
  tests.
\item Give every session, turn, and file an owner at creation---zero-turn
  included (I1).
\item Address files by content hash and make association rows idempotent;
  never trust names (I2).
\item Decide what a container may see, and enforce it at the lowest
  layer; write down the known bypasses (I3).
\item Separate dependency faults from business errors on day one: one
  classifier, fixed user-facing copy, incident records that do not need
  the failing dependency (I4).
\item If money or usage will ever be recorded, model unknown
  explicitly---never as zero---and freeze precision per layer before the
  first charge (I5, I6).
\item Build streaming with a defined terminal frame, and test that usage
  survives the whole path; the terminal frame is a billing boundary.
\item Prove retry and watchdog behavior on the real exception shapes and
  the real entry points, not on the shapes you expected (I7, I9).
\item Enforce denials at execution, pair every gate with an allow-case,
  and demonstrate each assertion goes red once (I8).
\item When one path in an action family changes, sweep its siblings for
  the same fork (I10).
\item Keep authoritative state out of process memory; rehearse a restart
  (I11).
\item Require positive evidence of completion; a failure must never
  count as done (I12).
\item Install one gate shared by local runs and CI, measure the baseline
  before blaming a change, and treat green as a point-in-time claim.
\item Keep a numbered, machine-checked evidence ledger and a small
  charter that survives contact with parallel work; budget line counts
  and review rounds explicitly, because they are cheap compared with
  re-deriving lost semantics.
\end{enumerate}

What this retrospective cannot claim---no controlled comparison, no
distributed production validation, no completed knowledge base---is
enumerated in \S\ref{sec:limits}. The project continues at
\url{https://github.com/zhaiwenjia/FlyingAgent}, not yet open-sourced at
the time of writing \citep{flyingagent-repo}.

\bibliography{refs}

\end{document}